\documentclass[conference]{IEEEtran}
\usepackage{times}
\usepackage[numbers]{natbib}
\usepackage{amsmath,amssymb}
\usepackage{booktabs}
\usepackage{graphicx}
\usepackage{xcolor}
\usepackage[bookmarks=true,hidelinks]{hyperref}
\usepackage{makecell}
\usepackage{capt-of}
\usepackage{stfloats}
\hypersetup{pdftitle={ARISE: Rehearsing Robot Actions with a Self-Evolving Stage-Structured Skill Tree},pdfauthor={Mu Huang, Yubin Hu, Liangjun Xing, Kerui Ren, Tao Lu, Bo Dai, Yinghao Xu},pdfsubject={},pdfkeywords={}}

\newcommand{\method}{ARISE}

\begin{document}
\title{ARISE: Rehearsing Robot Actions with a\\Self-Evolving Stage-Structured Skill Tree}
\author{
  \IEEEauthorblockN{
    Mu Huang\textsuperscript{1,2},
    Yubin Hu\textsuperscript{2,\textdagger},
    Liangjun Xing\textsuperscript{2},
    Kerui Ren\textsuperscript{3},
    Tao Lu\textsuperscript{4},
    Bo Dai\textsuperscript{5,\textdagger},
    Yinghao Xu\textsuperscript{6,2}}
  \IEEEauthorblockA{%
    \textsuperscript{1}Fudan University \quad
    \textsuperscript{2}Robbyant, Ant Group \quad
    \textsuperscript{3}Shanghai Jiao Tong University \quad
    \textsuperscript{4}Brown University \\
    \textsuperscript{5}University of Hong Kong \quad
    \textsuperscript{6}The Hong Kong University of Science and Technology
    \qquad \textsuperscript{\textdagger}Corresponding authors}
}
\maketitle

\begin{abstract}

Recent agentic manipulation systems pair pretrained robot policies with vision-language models (VLMs) for high-level planning and failure recovery.
However, even with accurate planning, execution remains bottlenecked by imprecise action proposals causing irreversible failures beyond post-hoc intervention.
In this work, we propose  \method{} (Action Rehearsal with Iterative Stage-wise Evolution), in which a VLM inspects each proposed tool-center-point (TCP) trajectory before execution. 
Using images and on-demand 3D point queries, the VLM assesses the trajectory's expected physical consequences and decides whether to execute it unchanged or revise it.
To guide rehearsal, we organize natural-language instructions into a stage-structured skill tree that shares physical stage modules across tasks, specifying what to check, how to revise proposed motions, and when each stage is complete. ARISE automatically builds and evolves this tree from logged rollouts via offline recursive self-improvement (RSI), attributing failures to their causal stages, consolidating recurring corrections into shared modules, and selectively validating revisions before retaining them.
After three RSI rounds, \method{} improves frozen $\pi_{0.5}$ on RoboTwin~2.0 Hard to 94.2\% (+17.4\,pp) and InternW0-$\Delta$ on RoboDojo to 58.1\% (+34.1\,pp), while maintaining a skill tree with only 42\% of the words in equivalent flat per-task prompts.
The evolved skill tree also transfers zero-shot to unseen action sources, lifting LingBot-VLA2 to 96.0\% on RoboTwin and even a frontier VLM (GPT-6.2) from 3/10 under direct control to 10/10 when rehearsing its own action proposals on a physical Franka FR3.

\end{abstract}

\IEEEpeerreviewmaketitle

\section{Introduction}
\begin{figure*}[t]
\centering
\includegraphics[width=\textwidth]{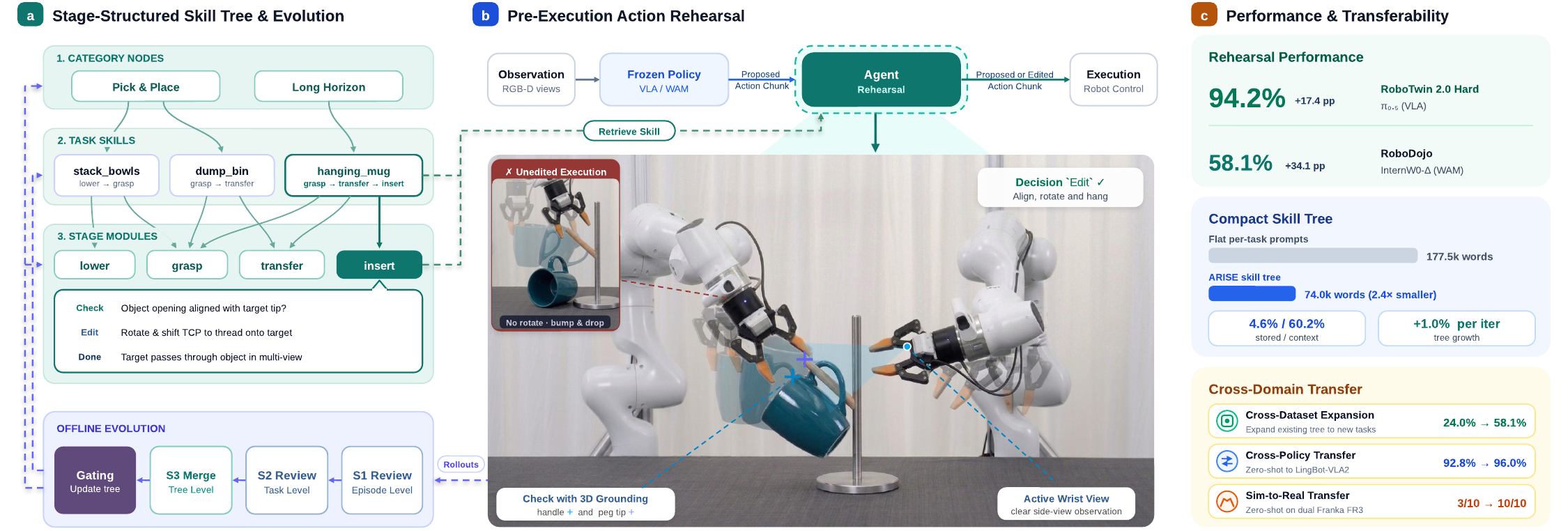}
\caption{\textbf{\method{} overview.} \textbf{(a) Stage-Structured Skill Tree \& Evolution:} category nodes, task skills, and shared stage modules evolve offline from logged rollout traces via S1--S3 and gated promotion ($\mathcal{T}_1 \!\to\! \mathcal{T}_3$). \textbf{(b) Pre-Execution Action Rehearsal:} placed between a frozen policy and robot control, the VLM retrieves compiled stage checks and uses 3D grounding alongside active wrist views to preview proposed action chunks, anticipating failures (inset) and editing flawed trajectories before execution. \textbf{(c) Performance \& Transferability:} \method{} lifts RoboTwin (94.2\%) and RoboDojo (58.1\%) with a $2.4\times$ smaller skill tree, transferring zero-shot across an unseen policy model and real dual-arm hardware.}
\label{fig:overview}
\end{figure*}

Pretrained robot policies, including vision-language-action models (VLAs)~\cite{pi05,lingbotvla2} and world-action models (WAMs)~\cite{motus,lingbotva,internw0delta}, generate fluent motions across diverse tasks, while vision-language models (VLMs) excel at spatial and physical reasoning. 
Recent agentic systems pair action policies with VLMs through upstream guidance~\cite{correctvla, vls}, execution monitoring and recovery~\cite{spotter,harnessvla}, or candidate selection~\cite{forewarn,veritas}. 
These approaches primarily leverage VLMs for high-level planning and action evaluation, leaving a critical gap in applying VLM reasoning to improve low-level action precision.

This gap highlights the potential of reasoning about the physical consequences of proposed trajectories to detect and correct spatial misalignments before they trigger irreversible failures.
We therefore introduce \method{} (\textbf{A}ction \textbf{R}ehearsal with \textbf{I}terative \textbf{S}tage-wise \textbf{E}volution; Fig.~\ref{fig:overview}), 
an action rehearsal framework in which a VLM inspects each proposed trajectory using visual observations and on-demand 3D point queries to decide whether to keep or revise it before execution.
To guide these decisions, we prompt the VLM with natural-language task skills that decompose a task into sequential atomic stages, specifying what to check, how to edit the trajectory, and when to advance to the next stage.
For example, the mug-hanging skill (Fig.~\ref{fig:overview}) instructs the VLM to check whether the proposed motion aligns the handle with the peg tip, adjust it if misaligned, and release the mug only after verifying that the peg passes through the handle.

Rather than handcrafting these task skills, \method{} automatically generates them from rollout traces.
For efficient and scalable recursive self-improvement (RSI), we organize these skills into a stage-structured skill tree.
Specifically, \method{} groups similar tasks into category nodes with workflow templates specifying typical physical stage sequences.
Common atomic stages in skills are also separated from task-specific instructions and abstracted into \emph{shared stage modules} reusable across different target objects.
This hierarchy enables our proposed iterative stage-wise evolution.
By aligning rehearsal decisions with physical stages, \method{} traces each failure to its causal stage and revises the corresponding rules.
To prevent regressions, \method{} selectively validates revisions on representative tasks before updating the tree.
Because the evolved tree encodes experience in world-frame tool-center-point (TCP) space, it transfers zero-shot across action sources, embodiments, and sim-to-real environments.

We evaluate \method{} across 92 simulated tasks on RoboTwin~2.0~\cite{robotwin} and RoboDojo~\cite{robodojo} using frozen VLA and WAM policies, alongside zero-shot deployment on a dual-arm Franka FR3 platform, to examine three core hypotheses:
\begin{itemize}
\item \textbf{H1: Pre-execution Action Rehearsal.} Given the same policy and stage guidance, inspecting and revising action proposals before execution improves task success and reduces both joint travel and VLM decisions compared with interventions based on execution feedback.
\item \textbf{H2: Effective and Compact Skill Evolution.} Iterative stage-wise evolution improves task success while limiting skill tree growth, and sharing stage modules reduces redundancy compared with equivalent flat per-task prompts.
\item \textbf{H3: Cross-Domain Skill Transfer.} Stage-level physical knowledge can transfer across different action sources, tasks, and robot embodiments. 
Moreover, simulation-evolved skills transfer unchanged to real-robot manipulation, even without a pretrained robot policy.
\end{itemize}

\section{Related Work}
\label{sec:related}

\paragraph{Pretrained Policy Models (VLAs and WAMs)}
VLAs such as $\pi_0$~\cite{pi0}, $\pi_{0.5}$~\cite{pi05}, and LingBot-VLA2~\cite{lingbotvla2} map observations and instructions directly to action chunks, while WAMs such as Motus~\cite{motus}, LingBot-VA~\cite{lingbotva}, and InternW0-$\Delta$~\cite{internw0delta} couple action generation with future world-state prediction. Despite their learned manipulation capabilities, these policies can produce motions that violate stage-specific geometric constraints. \method{} complements frozen VLAs and WAMs with explicit 3D physical reasoning to inspect and, when necessary, revise their proposed TCP trajectories before execution, without additional model training.

\paragraph{Robot Agents for Action Guidance}
Existing approaches improve pretrained policies through reward-based guidance, language corrections, and high-level planning~\cite{sera,correctvla,vls}, or through execution supervision and failure recovery~\cite{harnessvla,spotter,checkvla}. Other approaches use VLMs to generate control programs or directly issue robot commands~\cite{capx,robodawn}, without relying on learned visuomotor policies. Pre-execution verification methods~\cite{verivla,forewarn,veritas} use learned dynamics or visual verifiers to evaluate and select among sampled action candidates. In contrast, \method{} uses stage-specific physical constraints to inspect and revise proposed TCP trajectories before execution, without additional model training.

\paragraph{Skill Evolution from Execution Experience}
Existing approaches learn from execution experience by refining control programs~\cite{aspire,roborsi} or jointly improving agents and policy models~\cite{r2si}. Other methods accumulate and refine natural-language knowledge in the form of memories, playbooks, or agent skills~\cite{sera,rhd,physmem,skillrevise}. In contrast, ARISE evolves a compact skill tree for pre-execution action rehearsal, enabling the reuse and joint refinement of physical knowledge across tasks through shared stage modules.

\section{Pre-Execution Action Rehearsal}
\label{sec:rehearsal}

\method{} combines structured skill guidance with pre-execution spatial reasoning. The skill tree provides stage-specific checks and edits (Fig.~\ref{fig:overview}a), guiding the VLM to rehearse each proposed TCP trajectory (Fig.~\ref{fig:overview}b).

\subsection{Stage-Structured Skill Tree}

\label{sec:skill_tree}

To provide stage-specific guidance for pre-execution action rehearsal, \method{} represents manipulation knowledge as a skill tree $\mathcal{T} = (\mathcal{C}, \mathcal{K}, \mathcal{M})$, comprising category templates, task skills, and shared stage modules.

\paragraph{Shared stage modules ($\mathcal{M}$)}
Each module $m \in \mathcal{M}$ describes a reusable physical stage through \emph{Check--Edit} rules $\{(g_i, e_i)\}$ and a \emph{Done} criterion $\delta_m$. Each rule checks whether the proposed motion satisfies a physical or geometric condition $g_i$ and specifies the trajectory edit $e_i$ if violated, while $\delta_m$ marks stage completion from observable evidence. Updates to $m$ automatically propagate to all tasks referencing it.

\paragraph{Task skills ($\mathcal{K}$)}
Each task skill $\kappa_\tau \in \mathcal{K}$ defines the goal of task $\tau$, an ordered sequence of stage modules, and minimal task-specific constraints. For example, \texttt{hanging\_mug} requires aligning the handle with the peg tip, whereas the shared \texttt{insert} module provides reusable insertion rules.

\paragraph{Category templates ($\mathcal{C}$)}
Each category template $c \in \mathcal{C}$ captures conventions shared by a family of tasks, such as pick-and-place. It defines common stage names, the roles of the two arms, and dependencies between stages, guiding how \method{} initializes and evolves skills within that category.

Before each episode of task $\tau$, \method{} retrieves the task skill $\kappa_\tau$ and its referenced stage modules to construct the task prompt $C_\tau$ that guides stage progression and action rehearsal.

\subsection{Rehearsing One Action Chunk}
\label{sec:chunk_rehearsal}

\method{} represents each proposed $K$-step action chunk as a world-frame TCP trajectory $X_t \in \mathbb{R}^{K \times 16}$, encoding per-arm 3D position, quaternion, and gripper opening. Given a frozen VLA or WAM, forward kinematics maps its joint-space action chunk $A_t$ to $X_t$. Otherwise, as in our zero-shot real-robot deployment, the VLM proposes $X_t$ rehearses them directly.

At the beginning of each episode, we initialize the rehearsal VLM $\mathcal{D}$ with the system prompt $P$, the rehearsal guidance $C_\tau$, and the task instruction $\ell$. At each turn $t$, the VLM receives multi-view RGB observations $I_t$ and the proposed TCP trajectory $X_t$, then checks the stage-specific constraints.

The VLM identifies the active stage $s_t$ via the Done criteria and evaluates $X_t$ against the corresponding Check--Edit rules. To resolve spatial ambiguities, it can query 3D points through $\mathcal{T}_{\text{loc}}$ (\texttt{locate\_point}) using aligned depth or reposition the wrist camera across turns, producing:
\begin{equation}
(s_t,d_t,r_t,\tilde{X}_t)
=
\mathcal{D}(I_t,X_t \mid P,C_\tau,\ell,H_t;\mathcal{T}_{\text{loc}}),
\label{eq:rehearsal}
\end{equation}
where $H_t$ denotes the turn history, $d_t\in\{\texttt{continue},\texttt{edit}\}$ denotes the decision, $r_t$ denotes the reasoning, and $\tilde{X}_t$ denotes the edited trajectory ($\varnothing$ on \texttt{continue}). The robot executes $X_t$ on \texttt{continue} or $\tilde{X}_t$ on \texttt{edit}, mapped to joint commands via inverse kinematics for joint-controlled robots.

\method{} records stage-aligned rehearsal traces and episode outcomes for subsequent skill evolution.
\section{Iterative Stage-Wise Skill Evolution}
\label{sec:rsi}

\method{} builds and evolves the skill tree from rollout results (Fig.~\ref{fig:overview}a). Iteration~1 builds $\mathcal{T}_1$ from unannotated rollout videos of a frozen VLA or WAM without rehearsal. Subsequent iterations use stage-aligned rehearsal traces to attribute failures to causal stages, revise task rules and shared modules, and selectively validate updates on affected tasks. 

\subsection{Initializing the skill tree}
\label{sec:tree_init}

We predefine the task categories and provide two example category templates and three example task skills. To initialize $\mathcal{T}_1$, we collect policy-only rollout videos on development seeds disjoint from test seeds.
Guided by these examples, the VLM generates the remaining category templates, identifies each task $\tau$'s physical stages, and constructs each task skill $\kappa_\tau$ by reusing or creating shared stage modules with Check--Edit rules and Done criteria. Finally, it analyzes rollout failures to refine stage rules and task-specific constraints.

\begin{table*}[t]
\centering
\caption{Main benchmark results on RoboTwin~2.0 Hard (50 tasks, 500 episodes) and RoboDojo (42 tasks, five dimensions).}
\label{tab:main}
\footnotesize
\begin{minipage}[t]{0.49\textwidth}
\centering
\textbf{(a) RoboTwin~2.0 Hard (50 tasks)}\\[3pt]
\setlength{\tabcolsep}{3.6pt}
\begin{tabular}{llcc}
\toprule
Method & Type & Success (\%) & Min/ep \\
\midrule
$\pi_{0.5}$~\cite{pi05} & VLA & 76.8 & 3.1 \\
LingBot-VLA2~\cite{lingbotvla2} & VLA & 92.8 & 2.2 \\
GPT-6.2 Astra & VLM & 72.0 & 11.8 \\
\midrule
$\pi_{0.5}$ + Harness VLA~\cite{harnessvla} & Agent + VLA & 84.6 & 8.3 \\
$\pi_{0.5}$ + Spotter~\cite{spotter} & Agent + VLA & 71.8 & 7.1 \\
\midrule
$\pi_{0.5}$ + \method{} (ours) & Agent + VLA & \textbf{94.2} & \textbf{6.7} \\
LingBot-VLA2 + \method{} (ours) & Agent + VLA & \textbf{96.0} & \textbf{6.2} \\
\bottomrule
\end{tabular}
\end{minipage}
\hfill
\begin{minipage}[t]{0.49\textwidth}
\centering
\textbf{(b) RoboDojo (42 tasks, five dimensions)}\\[3pt]
\setlength{\tabcolsep}{3.6pt}
\renewcommand{\arraystretch}{1.14}
\begin{tabular}{llcc}
\toprule
Method & Type & Success (\%) & Score \\
\midrule
InternW0-$\Delta$~\cite{internw0delta} & WAM & 24.0 & 30.8 \\
GPT-6.2 Astra & VLM & 26.2 & 34.5 \\
\midrule
Spotter~\cite{spotter} & Agent + VLA & 36.5 & 43.3 \\
RoboDawn~\cite{robodawn} & Agent & 47.2 & 54.6 \\
WorldScape R$^2$SI~\cite{r2si} & Agent & 39.4 & 46.6 \\
\midrule
InternW0-$\Delta$ + \method{} (ours) & Agent + WAM & \textbf{58.1} & \textbf{64.6} \\
\bottomrule
\end{tabular}
\end{minipage}
\end{table*}

\subsection{Stage-Wise Diagnosis and Revision}
\label{sec:proposing_revisions}

In subsequent iterations $r \geq 2$ ($\mathcal{T}_{r-1} \rightarrow \mathcal{T}_r$), \method{} analyzes tasks with at least one failed development rollout and proposes skill revisions at three levels:

\paragraph{Episode-level diagnosis (S1)}
The VLM analyzes each failed rollout to identify the stage and cause of failure. For example, an object may fail to reach its target due to a missed grasp, a slip during transfer, or a misaligned release. S1 produces a stage-specific failure diagnosis.

\paragraph{Task-level revision (S2)}
For each task $\tau$, the VLM combines S1 diagnoses with successful rollouts to propose new or revised Check--Edit rules and Done criteria. It proposes local edits to $\kappa_\tau$ and passes candidate shared rules to S3.

\paragraph{Tree-level consolidation (S3)}
The VLM consolidates common rules from task-specific revisions in S2 into shared modules $m \in \mathcal{M}$ or category templates $c \in \mathcal{C}$, thereby eliminating redundant rules from individual task skills. The resulting updates are subject to selective validation.

\subsection{Selective Gating and Tree Evolution}
\label{sec:gating}

At each evolution iteration, \method{} tests the proposed revisions on fresh development seeds to limit overfitting to a fixed set of scenes. For a task skill $\kappa_\tau$ revised by S2, it reruns task $\tau$ and accepts the revision only if its development success rate improves over the previous tree's.

For a shared module $m$ revised by S3, \method{} tests both the tasks that prompted the revision (\emph{source tasks}) and a small set of other tasks that use $m$ (\emph{sentinel tasks}). The revision is accepted only if success improves on the source tasks without dropping on any sentinel task, retaining any associated category update alongside it. Accepted revisions are then applied to $\mathcal{T}_{r-1}$ to form $\mathcal{T}_r$ for subsequent rehearsals.

\section{Experiments}
\label{sec:experiments}

\subsection{Evaluation Protocol}
\label{sec:setup}

\paragraph{Benchmarks and data splits}
We evaluate \method{} across 92 simulated manipulation tasks and two real-robot tasks (Sec.~\ref{sec:real_robot}). Each simulated task uses 5 development seeds to initialize and evolve the skill tree and 10 disjoint test seeds to measure performance. RoboTwin~2.0 Hard~\cite{robotwin} comprises 50 bimanual tasks in SAPIEN. We use two frozen VLAs, $\pi_{0.5}$~\cite{pi05} and LingBot-VLA2~\cite{lingbotvla2}. RoboDojo~\cite{robodojo} spans 42 tasks across five generalization dimensions in Isaac Sim, tested with the frozen InternW0-$\Delta$ WAM~\cite{internw0delta}. This yields 500 and 420 test episodes per method, respectively.

\paragraph{Baselines and comparisons}
We use GPT-6.2 Astra with \texttt{high} reasoning effort for both online rehearsal and offline skill evolution. The standalone VLM baseline directly generates TCP trajectories without a pretrained robot policy or rehearsal. On RoboTwin~2.0 Hard (Table~\ref{tab:main}a), we evaluate Harness~VLA~\cite{harnessvla}, Spotter~\cite{spotter}, and \method{} under the same frozen $\pi_{0.5}$ checkpoint, VLM backbone, and simulator setup, also used for ablations in Table~\ref{tab:ablation}. On RoboDojo (Table~\ref{tab:main}b), we evaluate frozen InternW0-$\Delta$, standalone GPT-6.2 Astra, and \method{} on the same test seeds, and report published scores for Spotter~\cite{spotter}, RoboDawn~\cite{robodawn}, and WorldScape~R$^2$SI~\cite{r2si}.

\paragraph{Metrics}
We report mean success rate (\%) across test tasks, the benchmark score (\emph{Score}) on RoboDojo, and mean execution time per episode (\emph{Min/ep}). In Table~\ref{tab:ablation}, we additionally report cumulative joint-space path length (\emph{Joint Path}, rad) and the number of VLM decision turns (\emph{Turns}) per episode to assess motion and reasoning efficiency.

\subsection{Performance Across Policies and Benchmarks (H1, H3)}
\label{sec:main_results}

\paragraph{Performance against policy, VLM, and agent baselines}
On RoboTwin 2.0 Hard (Table~\ref{tab:main}a), \method{} improves the success rate of frozen $\pi_{0.5}$ from 76.8\% to 94.2\%, well above the 72.0\% achieved by standalone GPT-6.2 Astra. With the same policy checkpoint and VLM backbone, Harness VLA and Spotter achieve 84.6\% and 71.8\%, respectively, both below \method{}. \method{} also reduces mean episode duration to 6.7 minutes, compared with 8.3 for Harness VLA and 7.1 for Spotter. Notably, Spotter performs slightly worse than the frozen policy, possibly due to unnecessary interventions during execution. These results suggest that pre-execution rehearsal improves both task success and execution efficiency by preventing errors before they require recovery. The performance gains extend to RoboDojo (Table~\ref{tab:main}b), where \method{} improves frozen InternW0-$\Delta$ from 24.0\% to 58.1\%, compared with 26.2\% for standalone GPT-6.2 Astra and 47.2\% for the strongest reported agent baseline, RoboDawn.

\paragraph{Transfer across policies}
On RoboTwin, we transfer the entire skill tree evolved with $\pi_{0.5}$ to LingBot-VLA2 without rule edits or further evolution. This zero-shot transfer improves LingBot-VLA2’s already high success rate from 92.8\% to 96.0\%, reducing the failure rate by 44.4\%.

\paragraph{Transfer across benchmarks}
RoboTwin and RoboDojo differ in policy family (VLA vs. WAM), robot embodiment (Aloha vs. ARX-X5), and simulator (SAPIEN vs. Isaac Sim). We extend the RoboTwin skill tree to RoboDojo while keeping its existing category templates, shared stage modules, and 50 task skills unchanged. Across 42 new tasks, \method{} adds only one category template and two shared stage modules, demonstrating substantial reuse of physical stage knowledge across benchmarks.

\begin{figure}[t]
\centering
\includegraphics[width=\columnwidth]{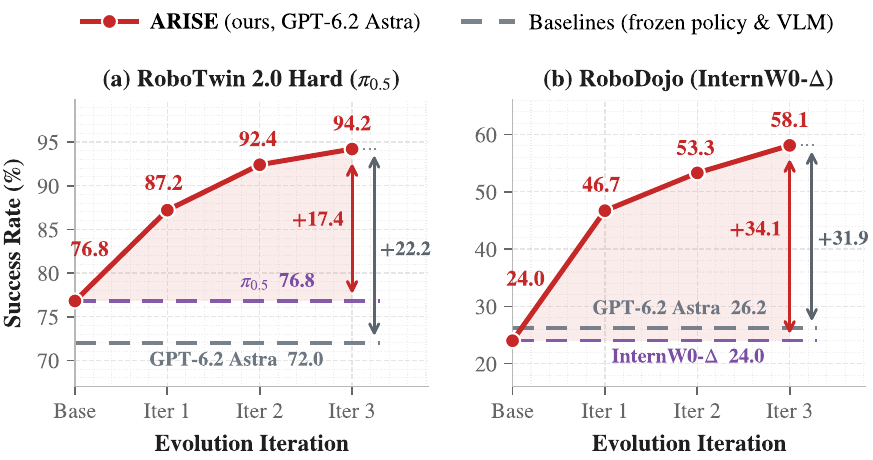}
\caption{Test success rate across evolution iterations on (a) RoboTwin~2.0 Hard ($\pi_{0.5}$) and (b) RoboDojo (InternW0-$\Delta$). Evolving the skill tree from $\mathcal{T}_1$ to $\mathcal{T}_3$ (\emph{Iter~1--3}) yields monotonic gains over the unguided base policies and standalone GPT-6.2 Astra without additional training.}
\label{fig:rsi}
\vspace{-0.2cm}
\end{figure}

\begin{figure*}[t]
\centering
\includegraphics[width=\textwidth]{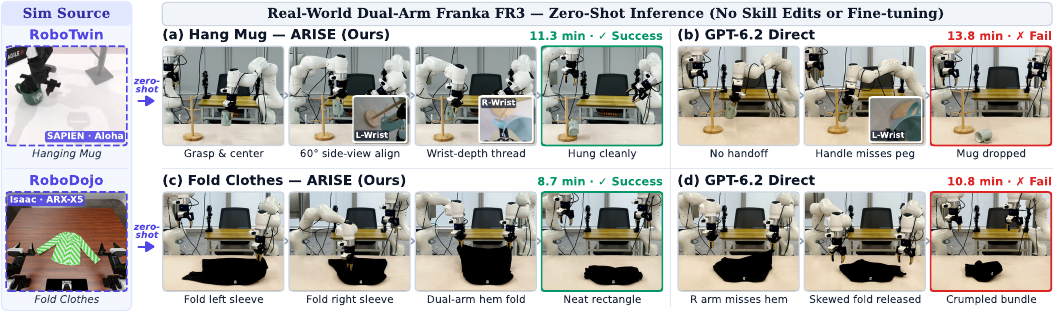}
\caption{Zero-shot sim-to-real transfer on a dual-arm Franka FR3 without skill edits or fine-tuning. \method{} reuses skills evolved on RoboTwin and RoboDojo (left). In \emph{Hanging Mug} (a), \method{} actively adjusts wrist-camera viewpoints to verify the alignment of the mug handle with the peg before release, whereas \emph{GPT-6.2 Direct} drops the mug due to misalignment (b). In \emph{Fold Clothes} (c), \method{} completes the sleeve and hem folds in sequence, whereas direct execution produces a misaligned fold (d). Episode durations are shown for the illustrated executions.}
\label{fig:real}
\vspace{0.2cm}
\end{figure*}

\subsection{Evolution Effectiveness and Compactness (H2)}
\label{sec:rsi_results}

\paragraph{Gains from iterative evolution}
To assess the benefits of iterative evolution beyond initialization, we evaluate $\mathcal{T}_1$ through $\mathcal{T}_3$ using frozen policies on both benchmarks (Fig.~\ref{fig:rsi}). Test success increases consistently across iterations, with gains of 7.0 percentage points over $\mathcal{T}_1$ on RoboTwin and 11.4 points on RoboDojo. While RoboTwin reaches 94.2\% after three iterations, RoboDojo still improves by 4.8 points from Iter~2 to Iter~3, suggesting that further evolution could yield additional gains on more challenging tasks.

\paragraph{Compactness and selective gating}
Across all 92 tasks, the evolved tree contains 74,040 words, compared with 177,463 words for equivalent flat per-task prompts. This reduction comes from sharing rules across tasks: the 18 shared stage modules account for only 4.6\% of stored words but provide 60.2\% of the guidance retrieved per task. S3 limits tree growth to 1.0\% per iteration by merging common rules into shared modules and pruning duplicates from individual task skills. Selective gating also reduces validation costs: \method{} re-evaluates only 46 of the 92 tasks by testing affected source and sentinel tasks rather than the full benchmark.

\subsection{Component Ablations (H1)}
\label{sec:ablation}

We ablate four components of \method{}: pre-execution rehearsal, active 3D localization, the evolved skill tree, and the frozen VLA (Table~\ref{tab:ablation}). All variants are evaluated on 10 RoboTwin~2.0 Hard tasks with 10 test seeds per task (100 episodes per variant). We use frozen $\pi_{0.5}$, the evolved tree $\mathcal{T}_3$, and GPT-6.2 Astra as the default setting, in which full \method{} achieves a 90.0\% success rate.

\paragraph{Pre-execution rehearsal}
In \emph{w/o Rehearsal}, we remove rehearsal instructions from the system prompt while retaining the same skill guidance, stage tracking, and 3D localization tools. Rather than inspecting proposed trajectories, the VLM monitors policy execution and decides at each turn whether to let $\pi_{0.5}$ act or take direct control based on the observed scene. Removing rehearsal reduces success from 90.0\% to 75.0\%, increases mean joint travel from 22.9 to 36.5\,rad, and increases VLM decision turns from 8.94 to 13.37. Without pre-execution trajectory inspection, policy errors may only be detected after execution, resulting in irreversible failures or additional recovery motions.

\begin{table}[t]
\centering
\caption{Mechanism ablations on a 10-task $\times$ 10-seed subset of RoboTwin~2.0 Hard (100 episodes per variant, GPT-6.2 Astra).}
\label{tab:ablation}
\footnotesize
\setlength{\tabcolsep}{4.5pt}
\begin{tabular}{lccc}
\toprule
Variant & Success (\%) $\uparrow$ & Joint Path (rad) $\downarrow$ & Turns $\downarrow$ \\
\midrule
\method{} (full) & \textbf{90.0} & \textbf{22.9} & \textbf{8.94} \\
\midrule
w/o Rehearsal & 75.0 & 36.5 & 13.37 \\
w/o Skill & 80.0 & 28.4 & 10.03 \\
w/o VLA & 78.0 & 36.4 & 12.55 \\
w/o 3D Locate & 74.0 & 27.7 & 13.73 \\
\bottomrule
\end{tabular}
\end{table}

\paragraph{3D localization, evolved skills, and pretrained policies}
Disabling 3D point queries in \emph{w/o 3D Locate} results in the lowest success rate of 74.0\% and increases VLM decision turns to 13.73. Without explicit 3D localization, contact depth and object alignment can be difficult to estimate from RGB observations alone, leading to additional correction attempts. In \emph{w/o Skill}, the VLM retains the rehearsal protocol and 3D localization tools but receives no stage-specific skill guidance. Success decreases to 80.0\%, and mean joint travel increases from 22.9 to 28.4\,rad. This suggests that general spatial reasoning alone may overlook physical constraints specific to each manipulation stage. Finally, in \emph{w/o VLA}, the VLM generates and rehearses its own action chunks using the same skill guidance. Success decreases to 78.0\%, while joint travel and VLM decision turns increase to 36.4\,rad and 12.55, respectively. These results show that rehearsal can guide manipulation without a pretrained robot policy, while benefiting from its learned visuomotor capabilities.

\subsection{Zero-Shot Sim-to-Real Transfer (H3)}
\label{sec:real_robot}

We evaluate zero-shot sim-to-real transfer on a physical dual-arm Franka FR3. We use the RoboTwin skill for \emph{Hanging Mug} and the RoboDojo skill for \emph{Fold Clothes} without further evolution or rule edits, across different robot embodiments, workspace layouts, and objects. On hardware, we use LingBot-Depth~\cite{lingbotdepth} to complete RGB-D camera depth for 3D localization, replacing simulator ground-truth depth.

Both methods use GPT-6.2 Astra to propose TCP trajectories with identical task skills and tools. The difference is that \method{} rehearses each proposed trajectory before execution, whereas \emph{GPT-6.2 Direct} executes it without rehearsal.

Across five trials per task, \method{} achieves five successes on both \emph{Hanging Mug} and \emph{Fold Clothes}, compared with one and two successes, respectively, for \emph{GPT-6.2 Direct}. Beyond trajectory correction, \method{} actively adjusts camera viewpoints when precise spatial reasoning is required. In \emph{Hanging Mug}, it uses the free right arm to obtain a clearer wrist-camera view and localize the handle and peg in 3D before release (Fig.~\ref{fig:real}a). In \emph{Fold Clothes}, the transferred skill guides the VLM to verify stage completion before proceeding to the next fold. These results demonstrate that physical knowledge evolved in simulation can guide real-robot manipulation through action rehearsal, without real-robot training data or further evolution.

\section{Conclusion and Limitations}
\label{sec:conclusion_limitations}
We presented \method{}, which combines the motor capabilities of pretrained robot policies with explicit physical reasoning through pre-execution action rehearsal. By anticipating and correcting potential failures, \method{} improves task success while reducing unnecessary motions and recovery attempts. Iterative stage-wise evolution further enables physical knowledge to accumulate in a compact skill tree independently of policy weights. Our experiments across RoboTwin~2.0, RoboDojo, and real-robot manipulation demonstrate the benefits of this knowledge representation for continual improvement and cross-domain transfer. The same evolved skills guide both frozen policies in simulation and the VLM’s own action proposals on a physical robot without further training.

\textbf{Limitations and Future Work.}
VLM inference introduces latency between observation and execution. In dynamic environments, scene changes during rehearsal may invalidate previously assessed trajectories, limiting our current approach to quasi-static manipulation. Future work will explore transferring evolved stage skills to faster models, extending action rehearsal to dynamic manipulation while preserving its physical reasoning capabilities.

\section{Acknowledgment}
This work was supported by Ant Group Research Intern Program.
We thank Linning Xu and Lihan Jiang for their helpful discussions.

\bibliographystyle{plainnat}
\bibliography{references}

@article{pi05,
  author = {{Physical Intelligence} and Kevin Black and Noah Brown and others},
  title = {{$\pi_{0.5}$}: A Vision-Language-Action Model with Open-World Generalization},
  journal = {arXiv preprint arXiv:2504.16054},
  year = {2025}
}

@inproceedings{forewarn,
  author = {Yilin Wu and Thomas Tian and Gokul Swamy and Andrea Bajcsy},
  title = {From Foresight to Forethought: {VLM}-In-the-Loop Policy Steering via Latent Alignment},
  booktitle = {Robotics: Science and Systems},
  year = {2025},
  doi = {10.15607/RSS.2025.XXI.076}
}

@inproceedings{veritas,
  author = {Mingtong Zhang and Dhruv Shah},
  title = {Visual Verification Enables Inference-time Steering and Autonomous Policy Improvement},
  booktitle = {Robotics: Science and Systems},
  year = {2026},
  doi = {10.15607/RSS.2026.XXII.079}
}

@article{aspire,
  author = {Runyu Lu and Yubo Wu and Ethan Kou and others},
  title = {{ASPIRE}: Agentic {/Skills} Discovery for Robotics},
  journal = {arXiv preprint arXiv:2607.00272},
  year = {2026}
}

@article{rhd,
  author = {Seungyeon Kim and Junhoo Lee and Minkyu Kim and others},
  title = {Recursive Harness Distillation across Agents for Robot Manipulation},
  journal = {arXiv preprint arXiv:2609.33378},
  year = {2026}
}

@inproceedings{skillrevise,
  author = {Yuxuan Liu and Zhaochen Su and Lingyun Xie and others},
  title = {{SkillRevise}: Improving {LLM}-Authored Agent Skills via Trace-Conditioned Skill Revision},
  booktitle = {Findings of the Association for Computational Linguistics: EMNLP},
  year = {2026}
}

@article{robotwin,
  author = {Tianxing Chen and Zanxin Chen and Baijun Chen and others},
  title = {{RoboTwin 2.0}: A Scalable Data Generator and Benchmark with Strong Domain Randomization for Robust Bimanual Robotic Manipulation},
  journal = {arXiv preprint arXiv:2506.18088},
  year = {2025}
}

@article{roborsi,
  author = {Zimo Wen and Yijin Chen and Yuxuan Cao and others},
  title = {{RoboRSI}: Stable, Efficient, and Reusable Robot Self-Evolution in Complex Real-World Environments},
  journal = {arXiv preprint arXiv:2610.12424},
  year = {2026}
}

@article{sera,
  author = {Tingwen Du and Haoyu Guo and Hanxue Zhang and others},
  title = {From {VLM} Planners to Robotic Agents: Self-Evolving Harnesses for History-Dependent Manipulation},
  journal = {arXiv preprint arXiv:2610.29560},
  year = {2026}
}

@article{physmem,
  author = {Haoyang Li and Yang You and Hao Su and Leonidas Guibas},
  title = {{PhysMem}: Scaling Test-Time Memory for Embodied Physical Reasoning},
  journal = {arXiv preprint arXiv:2602.20323},
  year = {2026}
}

@inproceedings{pi0,
  author = {Kevin Black and Noah Brown and Danny Driess and others},
  title = {{$\pi_0$}: A Vision-Language-Action Flow Model for General Robot Control},
  booktitle = {Robotics: Science and Systems},
  year = {2025}
}

@article{lingbotva,
  author = {Lin Li and Qihang Zhang and Yiming Luo and others},
  title = {Causal World Modeling for Robot Control},
  journal = {arXiv preprint arXiv:2601.21998},
  year = {2026}
}

@inproceedings{motus,
  author = {Hongzhe Bi and Hengkai Tan and Shenghao Xie and others},
  title = {{Motus}: A Unified Latent Action World Model},
  booktitle = {Proceedings of the IEEE/CVF Conference on Computer Vision and Pattern Recognition (CVPR)},
  year = {2026}
}

@article{robodojo,
  author = {Tianxing Chen and Yue Chen and Zixuan Li and others},
  title = {{RoboDojo}: A Unified Sim-and-Real Benchmark for Comprehensive Evaluation of Generalist Robot Manipulation Policies},
  journal = {arXiv preprint arXiv:2607.04434},
  year = {2026}
}

@article{vls,
  author = {Shuo Liu and Ishneet Sukhvinder Singh and Yiqing Xu and Jiafei Duan and Ranjay Krishna},
  title = {{VLS}: Steering Pretrained Robot Policies via Vision-Language Models},
  journal = {arXiv preprint arXiv:2602.03973},
  year = {2026}
}

@article{correctvla,
  author = {Owen Kwon and Pablo Ortega-Kral and Arthur Bucker and Jean Oh},
  title = {What Can One Sentence Fix? {A} Failure Taxonomy and a Minimal Language Correction for Frozen {VLA} Policies},
  journal = {arXiv preprint arXiv:2608.29967},
  year = {2026}
}

@article{checkvla,
  author = {Yushan Liu and Peibo Sun and Xintao Chao and others},
  title = {{CheckVLA}: Execution-Time Verification with Action-Conditioned World Model for Long-Horizon Mobile Manipulation},
  journal = {arXiv preprint arXiv:2607.26789},
  year = {2026}
}

@article{verivla,
  author = {Xueli Sun and Yuxiang Lu and Yantong Liu and others},
  title = {{VeriVLA}: Adaptive Test-Time Verification for Flow-Based {VLAs} with Latent World Models},
  journal = {arXiv preprint arXiv:2610.21985},
  year = {2026}
}

@inproceedings{capx,
  author = {Letian Fu and Justin Yu and Karim El-Refai and others},
  title = {{CaP-X}: A Framework for Benchmarking and Improving Coding Agents for Robot Manipulation},
  booktitle = {Proceedings of the International Conference on Machine Learning (ICML)},
  year = {2026}
}

@article{harnessvla,
  author = {Yixian Zhang and Huanming Zhang and Feng Gao and others},
  title = {{Harness VLA}: Steering Frozen {VLAs} into Reliable Manipulation Primitives via Memory-Guided Agents},
  journal = {arXiv preprint arXiv:2607.08448},
  year = {2026}
}

@article{lingbotvla2,
  author = {Wei Wu and Fangjing Wang and Fan Lu and others},
  title = {From Foundation to Application: Improving {VLA} Models in Practice},
  journal = {arXiv preprint arXiv:2607.06403},
  year = {2026}
}

@article{spotter,
  author = {Long Li and Qichao Zhao and Yue Yang and others},
  title = {{Spotter}: Let the Embodied Model Lead, and the {VLM} Reflect for It},
  journal = {arXiv preprint arXiv:2609.36808},
  year = {2026}
}

@misc{r2si,
  author = {{Manifold AI Team}},
  title = {{$R^2$SI}: Recursive Robot Self-Improvement via a Bi-Level Agentic System with Agent--Model Co-Evolution},
  howpublished = {Technical report},
  year = {2026}
}

@article{internw0delta,
  author = {Xingyu Miao and Zizun Li and Baole Fang and others},
  title = {{InternW0-$\Delta$}: A World Action Model Bridging Predictive Dynamics and Actions with 20K+ Hours of Open Data},
  journal = {arXiv preprint arXiv:2609.31394},
  year = {2026}
}

@inproceedings{lingbotdepth,
  author = {Bin Tan and Changjiang Sun and Xiage Qin and others},
  title = {Masked Depth Modeling for Spatial Perception},
  booktitle = {European Conference on Computer Vision (ECCV)},
  year = {2026}
}

@article{robodawn,
  author = {Meng-Hao Guo and Zhe-Han Mo and Jia-Jun Wang and others},
  title = {Transferring the Intelligence of {VLMs} to Robotic Control},
  journal = {arXiv preprint arXiv:2609.22966},
  year = {2026}
}

\clearpage
\setcounter{figure}{0}
\setcounter{table}{0}
\renewcommand{\thefigure}{S\arabic{figure}}
\renewcommand{\thetable}{S\arabic{table}}

\makeatletter
\twocolumn[{%
  \begin{center}
  \makebox[\textwidth][c]{%
    \includegraphics[width=1.02\textwidth]
    {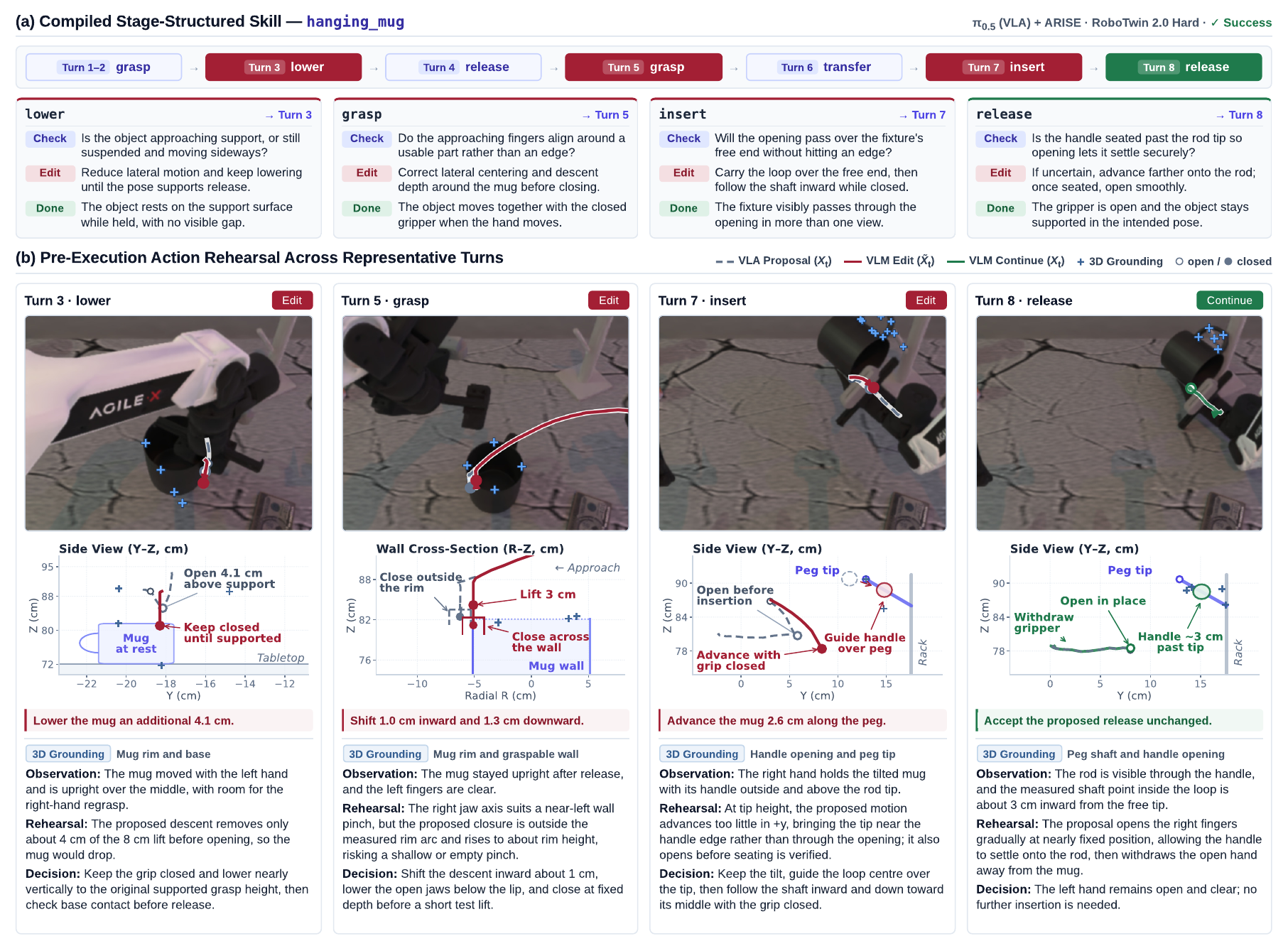}%
  }
\end{center}
\vspace{-0.5cm}
\captionof{figure}{\textbf{Action rehearsal in practice on \texttt{hanging\_mug} (RoboTwin 2.0 Hard, $\pi_{0.5}$ + ARISE).}
\textbf{(a)} The stage sequence and corresponding Check--Edit rules and Done criteria from the compiled task skill.
\textbf{(b)} Four representative rehearsal turns showing visual observations, 3D grounding, and the original VLM responses. The 2D trajectory projections illustrate how stage-specific physical reasoning translates into precise action corrections.}
\label{fig:rehearsal_walkthrough}
\vspace{0.2cm}%
}]
\makeatother

\appendix

\subsection{Action Rehearsal in Practice}
\label{app:practice}

Fig.~\ref{fig:rehearsal_walkthrough} illustrates a successful rollout of ARISE with frozen $\pi_{0.5}$ on the \texttt{hanging\_mug} task from RoboTwin 2.0 Hard. The task requires coordinated bimanual manipulation. The left arm first repositions the mug on the table, allowing the right arm to regrasp it, transport it to the rack, and thread its handle over a slanted peg before releasing the mug. The episode completes in eight rehearsal turns.

Before execution, ARISE retrieves the task skill and its referenced shared stage modules from the evolved skill tree $\mathcal{T}_3$ to construct the task prompt $C_\tau$. The prompt specifies the stage sequence and combines reusable physical constraints with task-specific instructions (Fig.~\ref{fig:rehearsal_walkthrough}(a)). For example, the \texttt{insert} stage specifies how an opening should pass over the free end of a fixture. During rehearsal, the VLM grounds these abstract geometric relations in the observed mug handle and peg tip through on-demand 3D point queries, enabling precise corrections to the proposed TCP trajectory.

At each turn, frozen $\pi_{0.5}$ proposes an action chunk based on the latest visual observations. Given multi-view RGB observations and the proposed TCP trajectory $X_t$, the VLM first assesses the current scene and task progress (\textit{Observation}). It then reasons about the physical consequences of executing $X_t$ to identify potential violations of stage-specific constraints (\textit{Rehearsal}). This assessment informs its final \textit{Decision} to either accept $X_t$ unchanged (\textit{Continue}) or generate a corrected trajectory $\tilde{X}_t$ (\textit{Edit}) for execution.

By reasoning about stage-specific physical constraints, ARISE anticipates potential failures and corrects proposed actions before execution. In Turn~5, ARISE adjusts lateral alignment and grasp depth to establish stable contact with the mug wall. Even the same gripper-opening action warrants different decisions across stages. ARISE postpones release in Turn~3 until the mug reaches the table and in Turn~7 until the handle clears the peg tip. In Turn~8, 3D point queries confirm sufficient insertion depth, and the VLM accepts the proposed release unchanged. Stage-specific knowledge thus guides both trajectory refinement and stage progression

\end{document}